# Autonomous LLM-Guided Search Translates 2D Chemical Probing into Accurate 3D RNA Tertiary Ensembles

Tristan Melfi[1], Irina Espejo Morales[2,3], Alan Chen[4,5], and Alisha N. Jones[1*]

Affiliations: [1]Department of Chemistry, New York University; [2]PolymathicAI; [3]Center for Data Science, New York University, [4]The RNA Institute, University at Albany, [5]Department of Chemistry, University at Albany

*corresponding author: aj3863@nyu.edu

## Abstract

Accurate 3D RNA structural models are vital for understanding biological function and designing RNA-targeting therapeutics. However, traditional biophysical approaches such as X-ray crystallography, NMR, and cryo-EM remain technically challenging and time-consuming, leaving the Protein Data Bank (PDB) with ~2,000 RNA structures compared to nearly 200,000 proteins. This severe data scarcity renders direct, end-to-end deep learning models (such as AlphaFold) ineffective for RNA. While high-throughput 2D chemical probing experiments offer an accessible alternative by measuring local nucleotide flexibility, their use has traditionally been restricted to informing 2D secondary structure prediction. Given the hierarchical nature of RNA, with primary sequence determining 2D structure and 2D structure governing 3D folds, it seems plausible that RNA 3D structures could be modeled from 2D chemical probing data. Here, we demonstrate that an autonomous AI agent, powered by a frozen Large Language Model (LLM), can bridge this gap by directly translating 2D chemical reactivity profiles into 3D distance restraints for tertiary structure reconstruction. Equipped with domain-specific tools for quantifying base flexibility, deriving distance restraints, and iteratively validating structures, our agent autonomously orchestrates the multi-step reasoning required to fold an RNA in 3D space. On a dataset of 148 RNAs, the agent generated structures as close as 3.18 Å to a target PDB structure by heavy-atom RMSD, validating 2D probing as a robust proxy for 3D modeling while compressing nearly three years of manual heuristic engineering into three months of autonomous development. These results establish a novel paradigm for RNA structure determination and demonstrate that reframing biophysical modeling as an LLM-guided constrained search can unlock entirely new methods from accessible experimental data.

**Keywords:** RNA, 3D structural modeling, conformational dynamics, large language model, Claude, chemical probing, SHAPE, DMS

# Introduction

Obtaining experimentally-derived 3D structures for even the simplest RNA molecules is challenging. X-ray crystallography and cryo-EM are hindered by the flexible nature of RNA (J. Zhang & Ferré-D’Amaré, 2014)(Bonilla & Kieft, 2022), which complicates the acquisition of clear electron densities and high-resolution maps. NMR spectroscopy also faces limitations due to spectral overlap among nucleotides (H. Zhang & Keane, 2019), making it difficult to assign resonances for 3D structure modeling. Moreover, cryo-EM is better suited for RNAs larger than ~40 kDa (K. Zhang et al., 2019), while NMR is effective for RNAs smaller than ~30 kDa without costly isotope labeling schemes (Lu et al., 2010)(Nelissen et al., 2008). These constraints result in a slow pace of structure determination, which is not scalable to the vast number of RNA molecules identified across different organisms. Consequently, only around 2,000 RNA tertiary structures have been resolved to date.

Computational approaches also suffer due to the lack of labeled structural information. The approximately 2,000 RNA structures in the Protein Data Bank (PDB) (Berman et al., 2000) are insufficient compared to the ~200,000 protein structures available, enabling the success of protein structure prediction tools like AlphaFold (Jumper et al., 2021). Nevertheless, several computational methods have been developed to predict RNA 3D structures, including ab initio, template-based, and deep-learning approaches. Ab initio methods aim to replicate the physical properties of a system by applying a force field to a simplified model (Li & Chen, 2023; Popenda et al., 2012), where a nucleotide is represented by a subset of its atoms. Template-based methods map sequences to structural fragments, refining these fragments to form complete structures (Xu & Chen, 2018)(Zhou et al., 2022). These two approaches, however, tend to poorly predict the overall shape of RNA, and would benefit from final refinement steps (Bernard et al., 2024b). Deep learning methods use simplified models to predict spatial transformations, subsequently rebuilding the full-atom structure (Townshend et al., 2021). This approach, however, is poor at reproducing non-canonical Watson-Crick base pairs and the stacking interactions between consecutive bases (Shen et al., 2022). Even AlphaFold3 struggles with complex or long RNA sequences (Bernard et al., 2024a). This lack of fine atomic details can hinder the characterization of RNA and the identification of drug targets during structure-based drug design.

Chemical probing experiments offer a powerful method for investigating the structure of RNA molecules by providing insight regarding the local dynamics of individual nucleotides (Wilkinson et al., 2006)(Lucks et al., 2011)(Zubradt et al., 2017)(Weng et al., 2020). Here, approaches like selective 2’ hydroxyl acylation analyzed by primer extension and mutational profiling (SHAPE-MaP) and dimethyl sulfate (DMS-MaP) experiments are routinely used to inform 2D structure predictions. Briefly, SHAPE reagents acylate the 2’OH group of flexible nucleotides, and DMS methylates the N1 and N3 of adenosine and cytosine, respectively, of predominately single-stranded nucleotides. Through sequencing-based-readouts, modified nucleotides are identified and mapped. The tendency for a chemical probing reagent to react with a nucleotide is reliant on the base's ability to sample states that enhance its rate of reaction with the probe.

Given that RNA is hierarchical in nature, it has been hypothesized that there is a correlation between chemical probing reactivity and 3D structures. Initial investigations into solvent accessibility found no direct correlation with probe reactivity. However, McGinnis *et al.* established a structural mechanism for SHAPE probing, showing that reactivity is directly governed by local 3D backbone geometry where non-bridging phosphate oxygens positioned within ~3.4 Å of the 2′-OH group act as general bases (McGinnis et al., 2012). Building on this, Frezza *et al.* used extensive molecular dynamics simulations to demonstrate that chemical probing reactivities directly reflect nucleotide-level conformational flexibility and time-dependent structural fluctuations rather than simple static accessibility or binary base-pairing (Frezza et al., 2019). The Yesselman lab found that DMS reactivity spans four orders of magnitude and correlates with specific atomic distances across noncanonical base pairs, demonstrating that chemical probing data can provide quantitative spatial restraints to guide 3D RNA structure prediction (Deenalattha et al., 2026). Similarly, tools like MARS-RNA have shown that 3D molecular dynamics trajectories can be systematically mapped to chemical probing reactivities, further confirming that probing data encodes rich, multi-scale 3D structural information (Frezza et al., 2019).

To leverage experimental probing in 3D prediction, computational tools such as SimRNA and Rosetta FARFAR incorporate chemical reactivity profiles as soft pseudo-energy penalties or secondary structure restraints to constrain 3D conformational sampling (Boniecki et al., 2016)(Boniecki et al., 2016; Watkins et al., 2020). However, these frameworks treated 2D probing data primarily as coarse secondary-structure filters or global soft penalties, rather than directly extracting explicit 3D spatial distance restraints from the reactivity profiles. Recent community benchmarks, including the Stanford Ribonanza 3D Folding competition and CASP16, demonstrate that supervised end-to-end deep neural networks struggle to map 2D chemical probing profiles directly to 3D atomic coordinates.

Rather than attempting to train a data-heavy end-to-end neural network, we reframe RNA 3D modeling as an LLM-guided constrained search task. Driven by a frozen LLM (Anthropic’s Claude), our autonomous agent ingests raw 2D chemical probing reactivities, directly translates them into quantitative 3D spatial distance restraints, and orchestrates domain-specific biophysical tools to generate and validate candidate structures without human intervention (**Figure 1**). By replacing black-box learning with an agentic, tool-assisted puzzle-solving framework, we bridge the gap between 2D chemical probing and high-resolution 3D RNA modeling, accomplishing in three months of automated orchestration what previously required nearly three years of manual heuristic engineering.

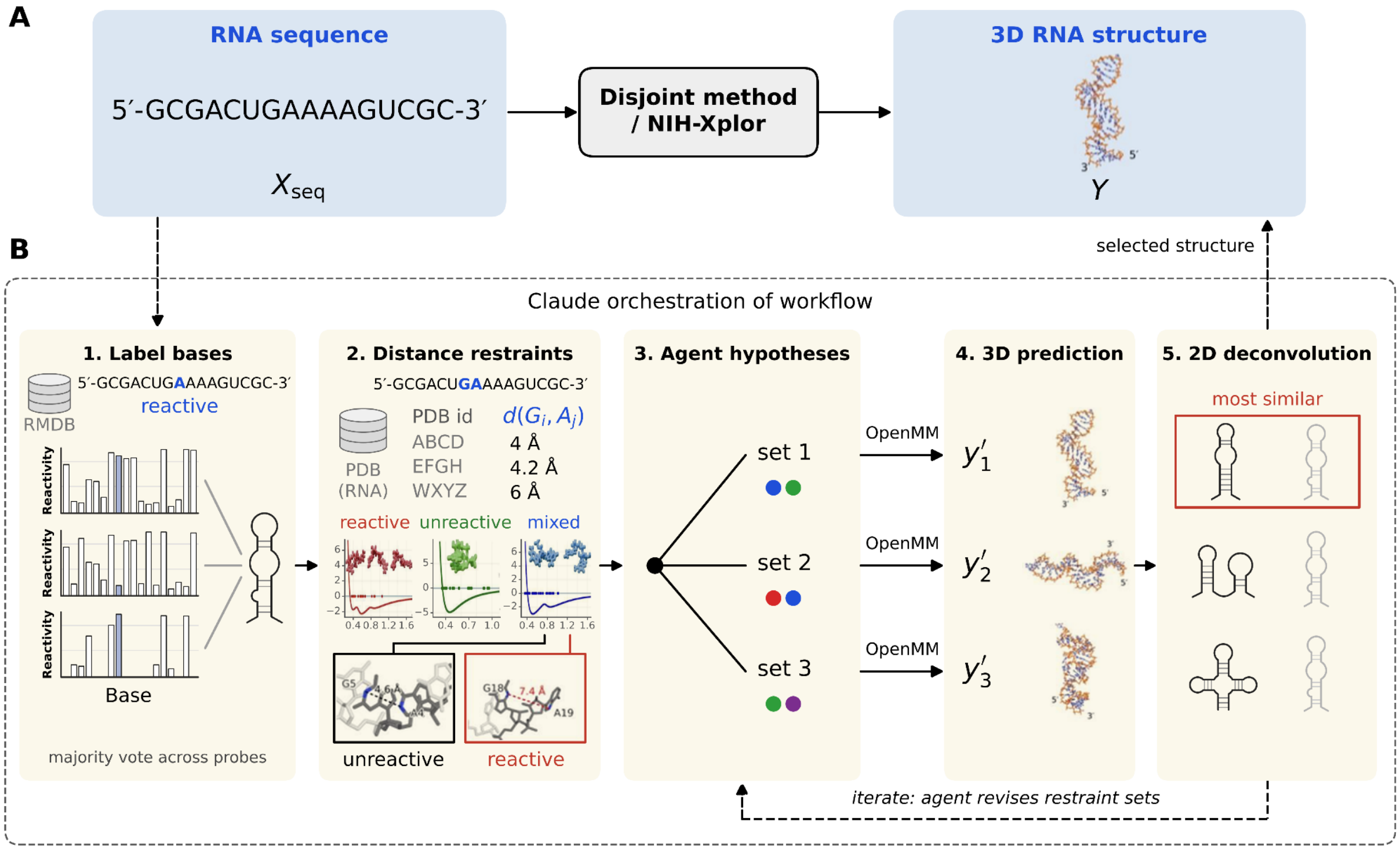

**Figure 1.** Overview of the structural modeling approaches. **A)** Inputs consist of an RNA sequence and the output is a 3D structure prediction. **B)** Method description step by step. 1. Each base is labelled according to its normalized chemical probing values and majority voting among all the different measurements. Using the normalized reactivities, we deconvolve them into a 2D structure. 2. Distance restraints are built based on 3D positions of the same base pairs in PDB RNA entries. 3. The agent considers all possible distance restraints and lists possible hypothesis as subsets of the restraints. 4. Each hypothesis leads to a 3D structure computed with OpenMM, and is 5. deconvoluted to its 2D structure and scored based on similarity with the combined RMDB 2D deconvolution.

## Methods

## Dataset Curation and Biophysical Preprocessing Pipeline

Agents based on Large Language Models (LLM) are uniquely positioned for handling manual data curation across large datasets: they can retrieve, match, and aggregate data according to context-dependent rules. Claude Code was equipped with execution scripts to systematically retrieve matching 3D structures from the Protein Data Bank (PDB) for RNA sequences deposited in the RNA Mapping Database (RMDB) (Cordero et al., 2012). The dataset incorporates experimental reactivity profiles generated from six distinct chemical probes: dimethyl sulfate (DMS), 1-methyl-7-nitroisatoic anhydride (1M7), N-methylisatoic anhydride (NMIA), benzoyl cyanide (BzCN), 2-aminopyridine-3-carboxylic acid anhydride (2A3), 1-cyclohexyl-(2-morpholinoethyl)carbodiimide metho-p-toluenesulfonate (CMCT). These datasets were retrieved from the RMDB or were generated in-house (from SHAPE-MaP and DMS-MaPseq experiments) (Arnold et al., 2025).

To ensure physical integrity, data filters restricted structural ingestion strictly to pure RNA molecules, automatically filtering out protein-RNA, ligand-RNA, and DNA-RNA co-complexes from the PDB (**Figure 2A**). In cases where experimental determination yielded structural ensembles (such as NMR-derived entries), the agent was instructed to parse the first representative model in the ensemble. The final dataset comprised 148 distinct RNA targets across 15,247 experimental reactivity profiles derived from X-ray crystallography and NMR spectroscopy (**Table S1**).

After retrieval of RMDB chemical probing data, the agent performed data normalization using an interquartile range (IQR) scheme provided in its environment (Gumna et al., 2020). Nucleotides were classified into binary reactivity states using a reactivity threshold cutoff of 0.75. Nucleotides displaying normalized reactivity less than 0.75 were classified as unreactive, while reactivities greater than or equal to 0.75 were classified as reactive (**Figure 2A**). For nucleotides evaluated across multiple probing reagents, a majority-voting consensus was applied: if more than 50% of the experimental profiles indicated reactivity above the 0.75 threshold, the nucleotide was assigned a 'reactive' state.

## Motif Tokenization and Multi-Modal Potential Derivation

After normalization, the agent tokenized 3D PDB structures into local motif primitives by labeling nucleotide pairs along the primary sequence in a strict $5' \rightarrow 3'$ direction. Tokens were extracted based on the following predicates: nucleotides are initially categorized based on their locations relative to each other in the sequence. Bonded nucleotides are directly linked by their phosphodiester bonds ($N_i$ - $N_{i+1}$); nonbonded nucleotides are spaced by one nucleotide in the sequence ($N_i$ - $N_{i+2}$) (**Figure 2A**).

The pairs of nucleotides are further organized based on their normalized reactivity scores. Unreactive pairs are instances where both participating nucleotides are unreactive. Mixed pairs follow as one nucleotide being unreactive and the other reactive. Reactive pairs include instances where both nucleotides are considered reactive. These tokens serve to organize a 3D structure into modular units, which encode conformational variability.

This classification scheme yielded six general motif classes. Additionally, we included a motif class for canonical Watson-Crick-Franklin base pairs; these were identified from 3D annotations calculated using Barnaba. This motif class is agnostic to the participating base’s reactivity.

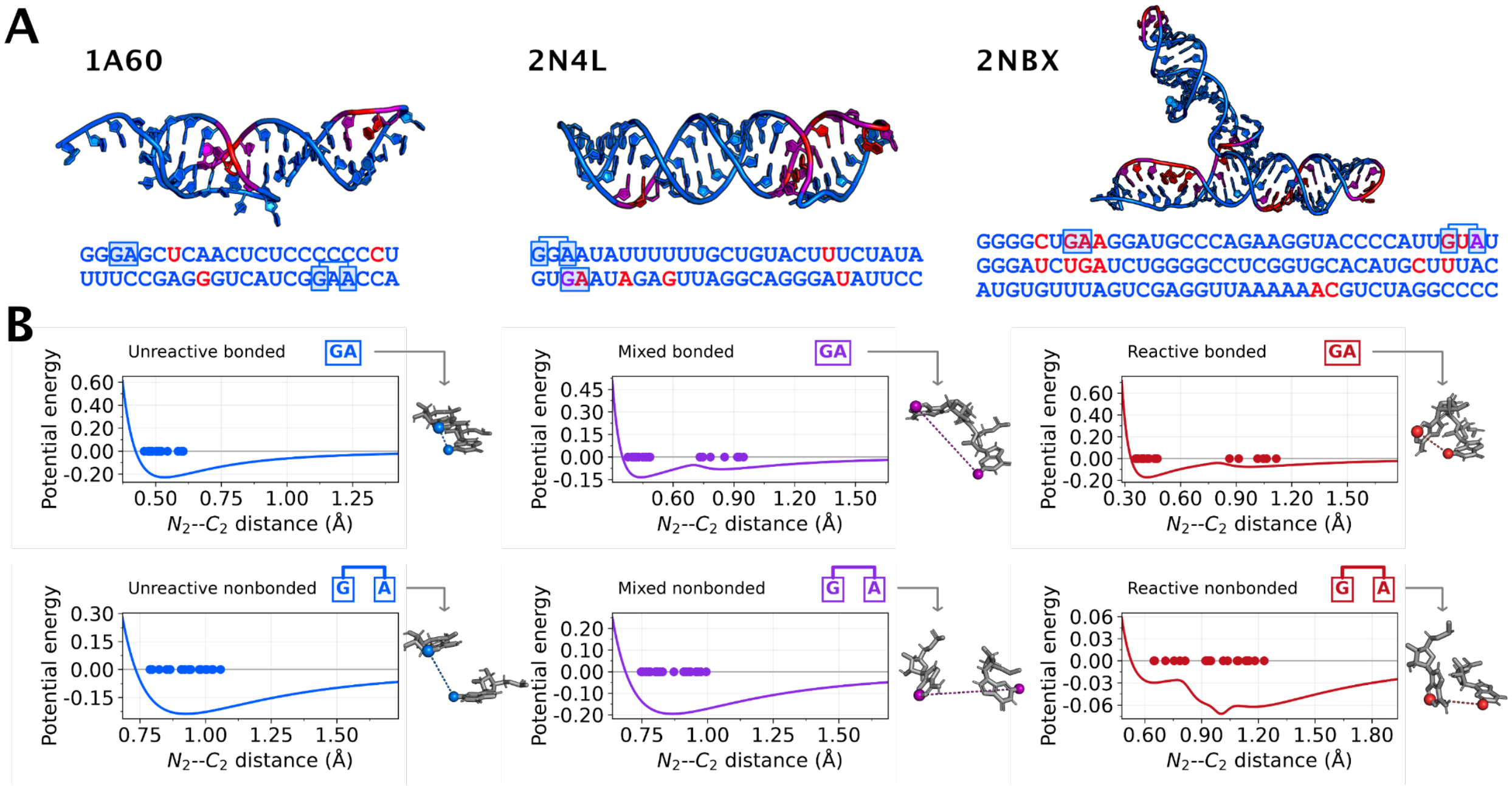

**Figure 2.** Structure tokenization distance distributions. **A)** RNA structures (PDB ID is listed) and corresponding reactivity data from the RMDB (blue: unreactive; red: reactive). GA tokens are boxed. **B)** GA token distance distributions plots, fitted to pseudo Lennard-Jones energy function. A 3D representation of the GA tokens for each respective motif class (unreactive/mixed/reactive bonded and unreactive/mixed/reactive nonbonded) is shown.

Across the 145 PDB structures, we identified a total of 18,037 tokens. Across all token instances, we sampled approximately 15 million atom-atom pairs to turn into per-token distance restraints.

For each motif token, the agent extracted all pairwise atom-atom distances and applied a single-linkage hierarchical clustering scheme using a distance cutoff of 0.5 Å. Clusters accounting for less than 10% of total observations were discarded as noise. Each surviving cluster $i$ was parameterised to construct a multi-modal, modified Lennard-Jones potential $F(r)$ (**Figure 2B**), formulated as:

$$F(r) = \sum_i f_i(r) w_i(r)$$

where $f_i(r)$ represents the individual cluster potential and $w_i(r)$ represents a smooth, continuous switching window function:

$$f_i(r) = \alpha_i \left( \frac{\sigma_i^6}{r^6} - \frac{\sigma_i^3}{r^3} \right)$$

$$w_i(r) = s_{i-1}(r) s_i(r)$$

$$s_i(r) = \frac{1}{2} \left[ 1 - \tanh\left( k(r - r_i) \right) \right]$$

Here, $\alpha_i$ represents the population fraction of cluster $i$. $\alpha_i$ is computed once during the noise removal step and is not renormalized to account for distance variability introduced by a removed cluster. $\sigma_i$ corresponds to the $i$-th cluster average distance converted to its functional representation by $\sigma_i = x_{<i>} / 2^{\frac{1}{3}}$, with $x_{<i>}$ being the average distance within cluster $i$. $r_i$ denotes the intersection point between cluster potential $f_{i-1}$ and cluster $f_i$, and $k$ controls the transition slope. These continuous functions were output directly into a structured restraint library organized by motif class and atom-pair keys.

## Simulation Engines: Disjoint OpenMM vs. NIH-XPLOR Integration

The agent evaluated two distinct execution protocols to compute 3D atomic coordinates from derived restraint libraries: a disjoint structure engine and the NIH-XPLOR protocol (C. Schwieters et al., 2006; C. D. Schwieters et al., 2003). The agent was equipped with each software package and tasked with parsing its command-line interfaces and underlying protocols. Through iterative human-in-the-loop alignment, the agent presented its proposed execution workflows for human verification, refining its operational logic until it could manage each software package autonomously.

***Disjoint Structure Engine (OpenMM):*** We developed a biophysical engine wherein nonbonded empirical force fields are intentionally disabled, retaining only covalent bonded forces within OpenMM (Eastman et al., 2024). The reactivity-derived multi-modal potentials act as the sole organizer of tertiary contact geometry. Because multi-modal potentials encode dynamic conformational neighborhoods rather than fixed single-minimum targets, the engine enables simultaneous exploration of multiple solution states during folding.

***NIH-XPLOR Protocol:*** To interface with traditional simulated annealing protocols, the agent converted multi-modal distance distributions into single potential targets. The population-weighted average distance served as the target equilibrium distance, while the inverse variation of the average set the upper and lower distance bounds within NIH-XPLOR distance restraint tables. The agent integrated these tables into standard fold.py execution scripts to compute 200 candidate structures per target.

## Agentic Search of Compatible Distance Restraints

The disjoint method was originally developed as a deterministic workflow with the steps described in the two methodology sections above. When applying it to individual RNA sequences, much of the work went into deciding which distance restraints to impose on the simulation. Chemical probing measurements admit several structural interpretations, and even a collection of individually plausible restraints can be difficult to satisfy simultaneously by OpenMM, leading to unfeasible structures. In practice, choosing among all the restrictions involves human trial and error. When moving beyond a few RNA sequences towards the tens of thousands of sequences that have experimental chemical probing data available, this would be prohibitively expensive time-wise.

We thus re-frame the choice of distance restraints as a combinatorial search problem driven by an LLM-based agent. A particularly beneficial advantage of using an LLM as the search orchestrator is that it can incorporate most of the knowledge a scientist has on how to choose restraints, even if it cannot be described as a set of hard-coded rules. For instance, the interpretation of a low reactivity measurement depends on the chemistry of the probe and the identity of the nucleotide under consideration. An LLM can rely on published literature describing these dependencies when proposing restraints and revise its choices with new 3D simulation results.

To guide the search, we rely on the hypothesis of the hierarchical organization of RNA structure (Brion & Westhof, 1997). In particular, the lengths and connectivity of the strands joining two helices considerably restrict their relative orientations in three-dimensional space (Bailor et al., 2010). This suggests that it may be possible to narrow down the space of candidate folds by requiring that they deconvolve to the secondary structure of the RNA obtained from chemical probing measurements (**Figure 1B**). The main limitation of satisfying this criteria is related to degeneracy; distinct tertiary structures can share the same secondary structure. The extent of the success of this criteria is described below.

For each sequence, the agent proposes a set of distance restraints and runs the 3D simulation in OpenMM. Claude extracted the secondary structure of the resulting model with Barnaba and compared it against the expected secondary structure of the sequence (based on chemical probing data). Then, Claude calculated the Chebyshev distance of 2D structures from predictions to the experimental data as the score of the proposed structure. The agent has access to the score, the energies and diagnostics reported by OpenMM, and the history of restraint sets it has tried so far, but does not see the atomic coordinates of the resulting model. On the basis of this information, it chooses which restraints to try next, while retaining the structures with the best scores.

Each of the steps described in the preceding subsections are available to the agent as a command-line tool (CLI), written in Python or C#. Alongside each tool, we provided a ‘skill.md’, a short document describing how to use it, how the tool works internally, and known limitations or failure modes. The OpenMM skill, for example, includes the equations of the potentials used in the disjoint method so that the agent can consult the precise form of the interactions it is imposing. We also supplied reference notes on base-pair geometries, chemical probes, and the interpretation of nucleotide reactivities.

The agent occasionally encountered difficulties during development. For example, early OpenMM runs would sometimes crash or produce compact clusters of overlapping nucleotides which required human steering. The agent accepted these outcomes as evidence that it had chosen the wrong restraints. Once a human pointed out that the simulations themselves had failed, the agent recorded the distinction in a persistent memory log and discarded such runs in subsequent sessions.

We used Claude Code Opus 5.5 for the experiments reported here. The same tools and skills can be used with open-weight models through OpenCode. Each prediction ran in an isolated container with no internet access and no copy of the target PDB file. We used the experimental coordinates only after the search concluded, to report the heavy-atom RMSD of the predicted structures. Each tool was tested against human-written cases with known outputs. Experiments were carried out on the NYU Torch cluster using 16 CPUs, a single I40 GPU, and took an average of 30 seconds to a full minute per instance of a sequence.

## Results and Evaluation

### Benchmark Evaluation on Experimental Datasets

We evaluated the agentic framework across 3 RNA targets that were left out of the library generation. These include 2L2J (Stefl et al., 2010), 2LV0 (O’Neil-Cabello et al., 2004), and 2N7X (Chen et al., 2016) (**Figure 3A-C**). Our chemical probing distance restraint data most closely resembles the nuclear Overhauser effect (NOE) distance restraints derived from NOE spectroscopy (NOESY) experiments. To this end, we compared structures predicted using chemical probing-derived distance restraints against structures calculated solely with NOE restraints (retrieved from the BMRB). Structural accuracy was quantified against the published, high-resolution 3D structure (from the PDB) using heavy-atom Root Mean Square Deviation (RMSD).

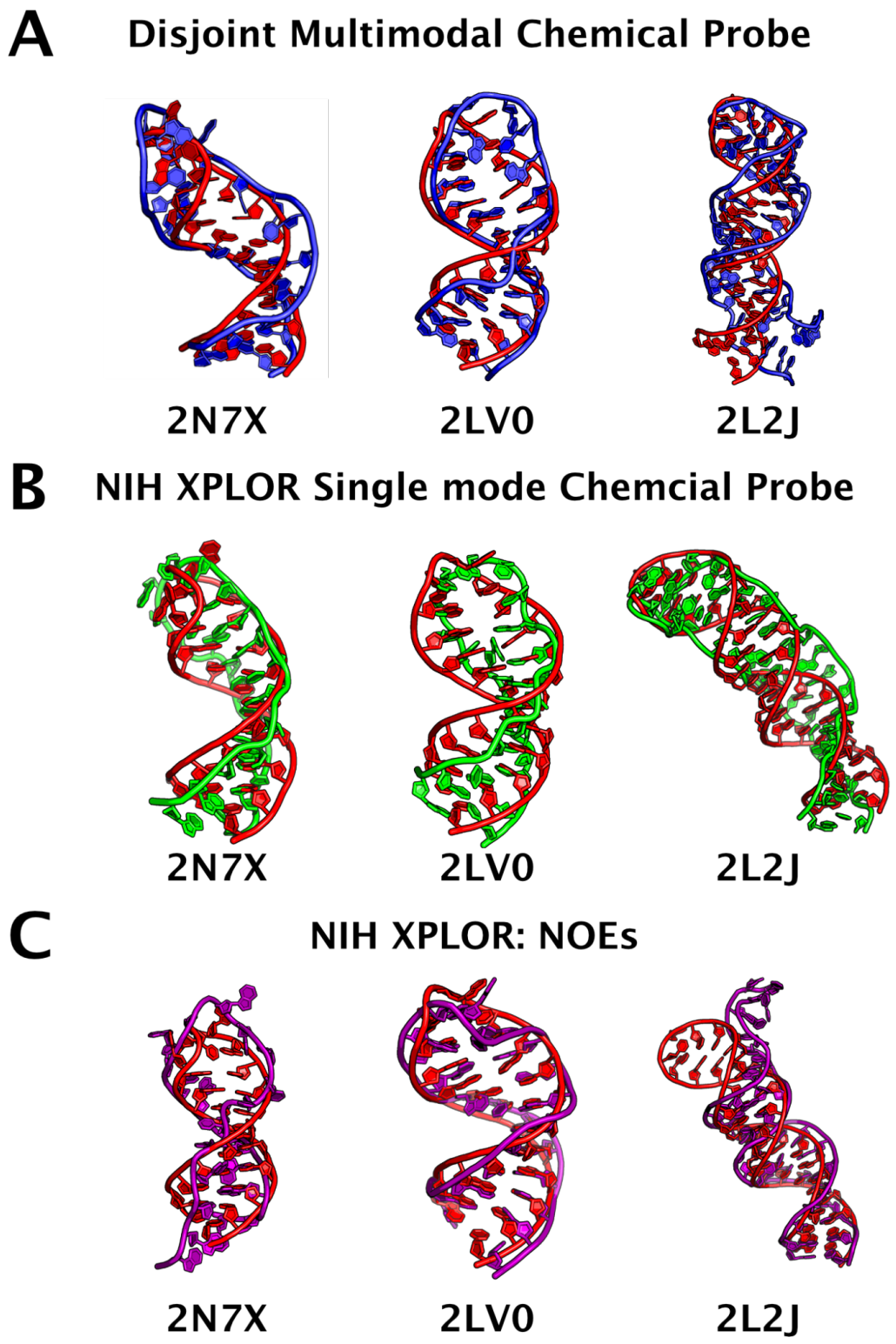

**Figure 3.** Evaluation of prediction engine models with different restraint implementations. **A)** The disjoint multimodal method, supported by chemical probing restraints. **B)** The NIH-XPLOR method, supported by chemical probing restraints. **C)** The NIH-XPLOR method, supported by nuclear Overhauser effects (NOEs). In all structural models, red represents the published solution.

Across benchmark targets, reactivity-derived distance restraints in the disjoint prediction engine consistently outperformed traditional NIH-XPLOR simulated annealing protocols (**Table 1**). By disabling empirical nonbonded force fields that frequently introduce steric biases in non-canonical loops, the multi-modal restraint network successfully guided tertiary folding into high-resolution native neighborhoods.

**Table 1.** RMSDs and the corresponding number of restraints for each engine-generated model.

| Target RNA System | 2N7X | 2LV0 | 2L2J |
|---|---|---|---|
| Chemical Probe Distance Restraints + Disjoint Engine (Å) RMSD | 5.035 Å<br>34,697 restraints | 4.818 Å<br>36,762 restraints | 5.409 Å<br>68,666 restraints |
| Chemical Probe Distance Restraints + NIH XPLOR (Å) RMSD | 5.428 Å<br>34,697 restraints | 5.119 Å<br>36,762 restraints | 9.307 Å<br>68,666 restraints |
| NOE Distance Restraints + NIH XPLOR (Å) RMSD | 7.776 Å<br>169 restraints | 4.640 Å<br>347 restraints | 7.375 Å<br>862 restraints |

## Agentic Search of Compatible Distance Restraints

We implemented the iterative agentic optimization protocol outlined in **Figure 1** to determine whether knowledge of RNA secondary structure could be used to curate the large number of distance restraints derived from chemical probing data. For 2N7X, Claude identified 24,510 restraints for removal, including all hydrogen–hydrogen restraints and a subset of sugar–sugar and phosphate–phosphate restraints based off their high frequency of violations. Interestingly, Claude did not eliminate any restraints involving nucleobase atoms. Instead, it selectively removed energy minima from multimodal restraints based on their compatibility with the expected geometry of the RNA secondary structure. Claude did not evaluate restraints within structurally variable regions, such as loops, where the secondary structure provided insufficient information to justify restraint removal. Despite the substantial reduction in the number of restraints, refinement using the curated restraint set yielded a structural ensemble that was more consistent with the original chemical probing data. These initial predictions using the curated restraints set more closely matched the 2D structure but still suffered from poor torsional angles. 2D structures do not encode such information, resulting in Claude being unable to find restraints that would directly correlate with specific angular values. To overcome this, Claude generated an OpenMM 8.6 (Eastman et al., 2024) refinement script using the OL3 RNA forcefield (Zgarbová et al., 2011) in explicit TIP3P water with a 100 mM concentration of K+ ions (Joung & Cheatham, 2008). Simulations were performed under Langevin dynamics (Izaguirre et al., 2010) at 330K. The curated restraints were kept on and weakened slightly to allow some flexibility, but ultimately ensuring that the initial prediction is a plausible 3D conformation and that a structure with corrected steric violations is compatible under these restraints. Claude ran this refinement protocol for 1.5 ns, resulting in a final 3D structure of 2N7X generated entirely from chemical probing data that closely resembles the NMR solution structure.

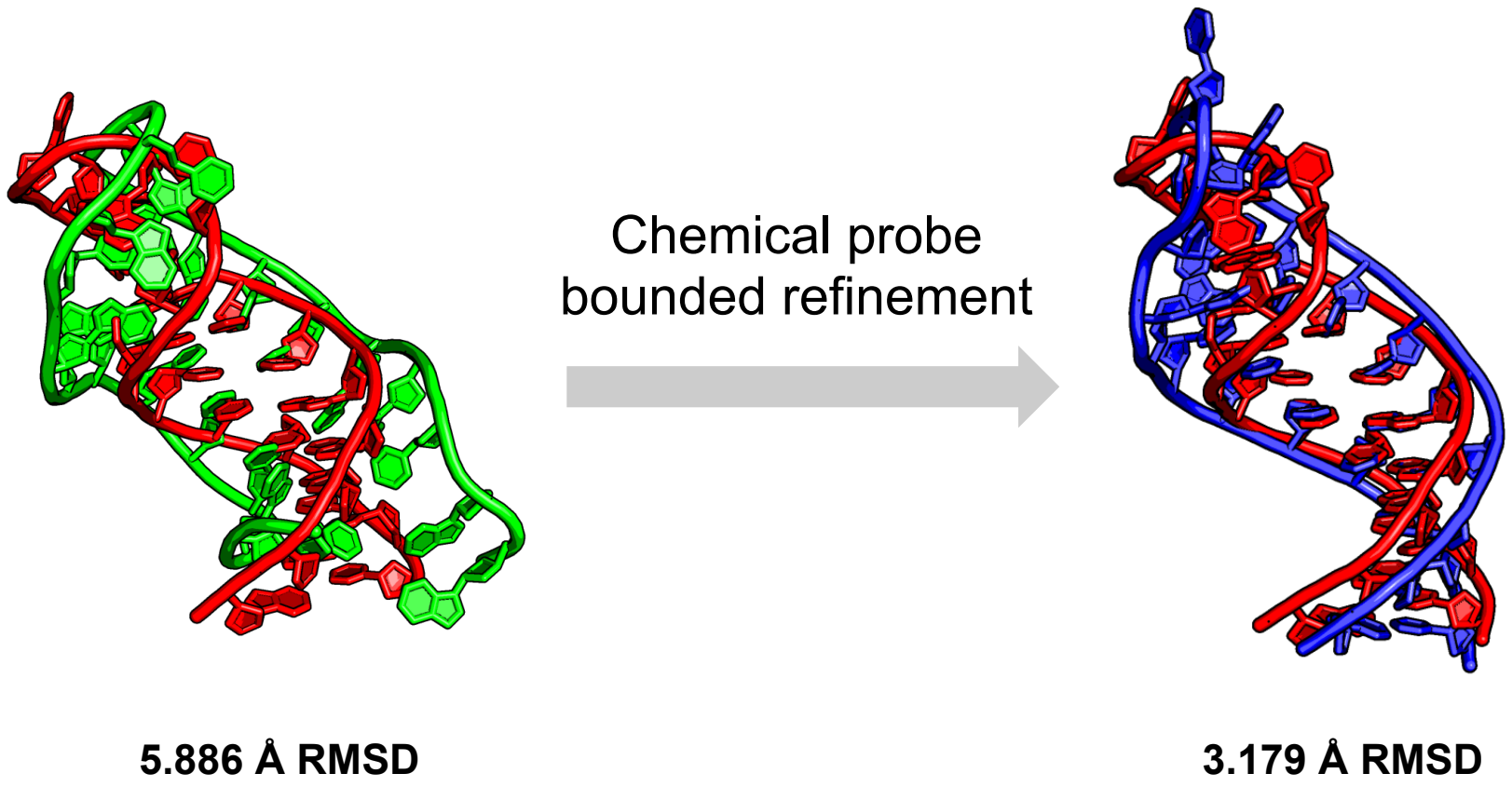

**Figure 4.** LLM agent-driven structure refinement of chemical probe biased 3D structures. Green: the most accurate initial prediction by 2D structure, Blue: the refined predicted structure, and Red: the published solution structure of 2N7X. Restraints used: 10,187

## Chemical Probe Steered Molecular Dynamics

Chemical probing experiments evaluate the flexibility of individual nucleotides. The data from these experiments thus represent the conformational ensemble for an RNA. Therefore, our chemical probe-derived restraints encode this diversity. The simplest reference point for defining such a neighborhood is the observed distance to another nucleotide, and in aggregate, we define the allowed global conformations for a molecule. The presence of multiple minima in our potentials provide the mathematical structure for far more numerous extrema in the molecule’s configuration space than that of single target distances making them more amenable to the less well geometrically defined structure of RNA. That being said, to investigate the ability for our chemical probe-derived restraints to facilitate such processes we performed all-atom molecular dynamics simulations with our restraints implemented and compared to an unbiased simulation for the 2N7X sequence. In our steered MD simulations, the restraints were weakened significantly to only guide the structure to alternate conformations, allowing the forces imparted by the force field to be the main driver of conformational diversity. Simulations were done using OpenMM 8.6 (Eastman et al., 2024) with the RNA.OL3 (Zgarbová et al., 2011) forcefield using TIP3P water and a 100 mM concentration of K+ ions (Joung & Cheatham, 2008) under Langevin dynamics (Izaguirre et al., 2010). We seeded each simulation setup with 7 replicas obtained from a melting simulation at 350 K to begin with diverse starting positions to further encourage conformational exploration. These replicas were then placed in another simulation at 300K with one set of replicas given our chemical probe-derived restraints and the other remaining unbiased, and ran for 1 microsecond each. The obtained trajectories were aligned to the published 2N7X structure and their trajectories projected to a lower dimensional representation using PCA with the Python library Scikit-Learn.

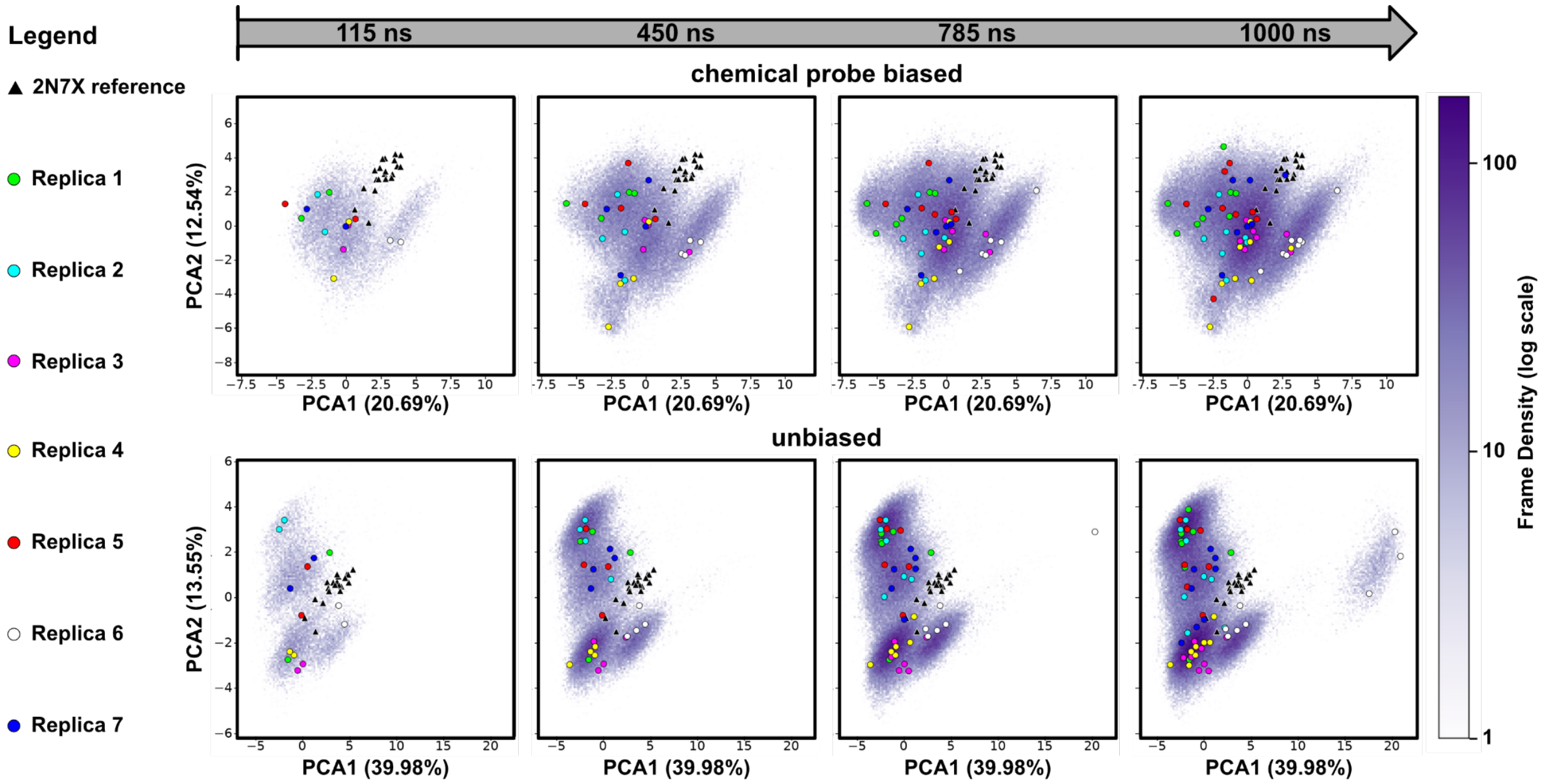

**Figure 5.** All atom MD simulations on biased and unbiased 2N7X replicas. The top row shows PCA projections from biased simulations; the bottom row shows unbiased simulations. Simulations were run for one microsecond.

With our chemical probe restraints defining conformational neighborhoods a priori, each replica quickly begins to explore these configurations with great efficiency. In our biased simulations, we observe a more diffuse heatmap indicating rapid conversions between structures while in the unbiased simulation each replica does not explore the same amount of space, we find their heatmap density concentrated to particular regions on their projections. It is only at 1 microsecond that we begin to see the presence of another major conformation in the unbiased case with the presence of a new island along the horizontal axis. Further, it is of note in the biased simulation that only a third of our data is represented along the first two major PC axes. In the unbiased case, over half of our data is along the first two axes. The inclusion of our chemical probe restraints generates significantly more complicated trajectories than that of our unbiased simulations, rendering these replicas trajectories poorly represented by a simple dimension reduction like PCA. The fact that our unbiased are quite well represented by these first two dimensions indicates that they were unable to generate trajectories to the same extent as the biased simulations. These higher-dimensional features observed in the biased simulations would be shorter-lived transition states between these replicas that the unbiased simulation was incapable of in the allotted simulation time.

## Discussion and Conclusions

RNA is conformationally dynamic, which makes it resistant to traditional structure prediction methods. This challenge also affects other flexible targets, such as intrinsically disordered proteins. Here, we show that higher-complexity tokens derived from chemical probing data support accurate structure prediction by defining a bounded space of physical properties within which a conformation can form.

Topological approaches to structure prediction offer a promising framework for difficult targets such as RNA. We define our topology by tokenizing solved 3D structures, organizing the conformational space available to nucleotide pairs by similarity so we can reconstruct 3D structures from compatible combinations of these restricted spaces. Because structure prediction is a multi-body problem, we cannot fix the conformation between every nucleotide pair in advance; instead, detailed distance restraints define a neighborhood of accessible distances and exclude poses that a pair should not sample. During pipeline development, adding broader dynamic data, such as all models in an NMR ensemble, often lowers prediction quality by introducing non-physical combinations of minima. This effect is strongest in the disjoint setup, which lacks explicit tertiary organization terms and often produces incoherent nucleotide clusters when atoms can overlap without steric penalties.

The disjoint method also simplifies sampling compared with traditional workflows by removing nonbonded forces, which substantially shrinks the configuration space. In physical tertiary rearrangements, nucleotides must navigate steric repulsion, distance penalties, and solvent drag that consumes energy needed for conformational change. Although our chemical probe restraint files contain tens of thousands of lines, they yield simpler trajectories because nucleotides can pass through one another along shorter paths, requiring far fewer simulation steps than empirical force-field engines. Removing nonbonded terms also makes the resulting structure depend primarily on the restraints rather than force-field biases. Likewise, random 3D seeding in the disjoint method does not guarantee initial proximity between sequential or distal nucleotides, unlike an extended starting chain where adjacent nucleotides begin next to each other. Consequently, accurate predictions reflect the information from chemical probing rather than starting geometry or force-field priors.

Our current tokenization does not yet model differences among chemical probes in reaction timescales or base preferences; incorporating those details may improve accuracy. Even so, treating more conformationally diverse reactive nucleotides as having broader conformational options proved sufficient to recover 3D structures. Although we identified roughly 1,200 pure RNA structures in the Protein Data Bank (PDB), we used about one-tenth of them in an extensively curated dataset for these results. Future versions can expand how reactivity profiles map to 3D folds and develop more memory-efficient restraints to handle larger, more complex RNAs. A pairwise distance restraint acts like a ball in configuration space, permitting infinitely many relative positions that satisfy the bound; across many nucleotide pairs, this allowed volume grows rapidly. Predicting complex multi-hairpin junctions will therefore require more information-dense restraints and formal rules for assigning tertiary interactions, since current models are limited to single hairpins where secondary structure provides fewer constraints.

Structure refinement typically requires extensive manual effort to separate experimental noise from valid signal. Using modern agentic large language models (LLMs), we automate much of this refinement, reducing months of work to an afternoon. To prevent shortcuts and keep the workflow generalizable to any input, we restrict the agent's information access and guide its reasoning through clear conceptual prompts. Natural language instructions let researchers encode domain intuition that is difficult to write as rigid code. As local models improve and agent swarms scale, large-scale structure screening can become much less costly.

Principal component analysis (PCA) of the two simulation sets supports that our chemical probe restraints capture biologically relevant RNA dynamics and accelerate conformational sampling in molecular dynamics (MD). This acts as a coarse 3D deconvolution: we recovered the published NMR structure while also sampling additional conformations and transitions not present in the deposited ensemble. Rather than remaining trapped in single basins, biased replicas connected across states. Although restraint scaling is arbitrary, these sampled states can serve as collective variables in unrestrained enhanced sampling to estimate populations and free-energy differences more efficiently than blind exploration. Unbiased MD can reach these states given enough time, but slow entropic barriers limit sampling within a fixed window. PCA variance agrees with this picture: the first two principal components explain over half of the variance in the unbiased trajectory, compared with roughly one-third in the biased trajectory, reflecting broader exploration of intermediates and transitions. Combining fast disjoint structure generation with restraint-guided atomistic MD offers a practical route toward high-throughput, data-driven RNA 3D characterization, especially if expanded with more diverse restraint inputs.

This work connects RNA chemical probing measurements to 3D tertiary structure prediction. We show that characteristic sequence reactivity patterns define conformational neighborhoods that can guide 3D modeling, using restraints derived from experimental RNA structures to encode physically plausible conformations. Validation across two initialization strategies shows that chemical probing restraints can assemble RNA 3D structures in general (extended starting models) and achieve higher target accuracy when paired with multi-modal restraints in the disjoint approach. Atomistic MD simulations further show that these restraints speed up exploration of the conformational landscape. Wrapping this workflow in a chemically constrained agentic AI pipeline lowers technical barriers so non-experts can run the same structure prediction workflow, establishing a general framework for experimental data-guided RNA 3D modeling.

## Acknowledgments

We would like to thank the members of the Jonesy Lab, including Harsha Venkatesh and Lucy Fallon, for useful comments and discussions.

## Funding

Funding to A.N.J.: National Science Foundation (NSF) 2243667.

# Table S1. PDB structures and RDAT files used for library generation

| PDB | Title | Datasets | Experiment/ probe sets | Set names |
|---|---|---|---|---|
| 1A60 | NMR STRUCTURE OF A CLASSICAL PSEUDOKNOT: INTERPLAY OF SINGLE-AND DOUBLE-STRANDED RNA | 12 | 5 | ETERNA_P50, P50LIB_2A3, P50LIB_DMS, POS240_2A3, POS240_DMS |
| 1AFX | UGAA EUKARYOTIC RIBOSOMAL RNA TETRALOOP | 2 | 2 | OK3TST_2A3, OK3TST_DMS |
| 1ANR | CIS-ACTING RNA REGULATORY ELEMENT (HIV-1 TAR) | 3 | 2 | ETERNA_R00, ETERNA_R84 |
| 1BZ2 | STABILIZATION OF THE ANTICODON STEM-LOOP OF TRNALYS,3 BY AN A+C BASE PAIR AND BY PSEUDOURIDINE | 14 | 9 | ARCHII_2A3, ARCHII_DMS, ETERNA_P90, M2PK90_2A3, M2PK90_DMS, P90LIB_2A3, P90LIB_DMS, PDB130_2A3, PDB130_DMS |
| 1BZ3 | STABILIZATION OF THE ANTICODON STEM-LOOP OF TRNALYS,3 BY AN A+C BASE PAIR AND BY PSEUDOURIDINE | 14 | 9 | ARCHII_2A3, ARCHII_DMS, ETERNA_P90, M2PK90_2A3, M2PK90_DMS, P90LIB_2A3, P90LIB_DMS, PDB130_2A3, PDB130_DMS |
| 1C2X | 5S RRNA STRUCTURE FITTED TO A CRYO-ELECTRON MICROSCOPIC MAP AT 7.5 ANGSTROMS RESOLUTION | 25 | 15 | 5SRRNA_1M7, 5SRRNA_CMC, 5SRRNA_DCP, 5SRRNA_DMS, 5SRRNA_SHP, ARCHII_2A3, ARCHII_DMS, PDB130_2A3, PDB130_DMS, PKBLNG_2A3, PKBLNG_DMS, POS240_2A3, POS240_DMS, SHPKNT_2A3, SHPKNT_DMS |
| 1E95 | Solution structure of the pseudoknot of SRV-1 RNA, involved in ribosomal frameshifting | 16 | 9 | ETERNA_P50, M2PK50_2A3, M2PK50_DMS, OK1LIB_2A3, OK1LIB_DMS, P50LIB_2A3, P50LIB_DMS, POS240_2A3, POS240_DMS |
| 1ESH | THE SOLUTION STRUCTURE OF THE STEM LOOP C 5'AUA3' TRILOOP OF BROME MOSAIC VIRUS (+) STRAND RNA | 2 | 2 | OK3TST_2A3, OK3TST_DMS |
| 1ESY | NMR STRUCTURE OF STEM LOOP SL2 OF THE HIV-1 PSI RNA PACKAGING SIGNAL REVEALS A NOVEL A-U-A BASE-TRIPLE PLATFORM | 8 | 8 | OK3TST_2A3, OK3TST_DMS, RFM100_2A3, RFM100_DMS, RFMREP_2A3, RFMREP_DMS, VIRWIN_2A3, VIRWIN_DMS |
| 1F84 | SOLUTION STRUCTURE OF HCV IRES RNA DOMAIN IIID | 14 | 7 | ETERNA_P50, M2PK50_2A3, M2PK50_DMS, OK1LIB_2A3, OK1LIB_DMS, P50LIB_2A3, P50LIB_DMS |
| 1FHK | NMR STRUCTURE OF THE 690 LOOP OF 16 S RRNA OF E. COLI | 1 | 1 | shape-1m7_shape-1m7 |
| 1FQZ | NMR VALIDATED MODEL OF DOMAIN IIID OF HEPATITIS C VIRUS INTERNAL RIBOSOME ENTRY SITE | 33 | 22 | ETERNA_P50, HCIRES_1M7, HEPCSC_1M7, M2PK50_2A3, M2PK50_DMS, OK1LIB_2A3, OK1LIB_DMS, OK2TRN_2A3, OK3TST_2A3, OK3TST_DMS, P50LIB_2A3, P50LIB_DMS, PDB130_2A3, PDB130_DMS, POS240_2A3, POS240_DMS, RFM100_2A3, RFM100_DMS, RFMREP_2A3, RFMREP_DMS, VIRWIN_2A3, VIRWIN_DMS |
| 1HS2 | SOLUTION STRUCTURE OF RNA HAIRPIN LOOP UUAAGU AS PART OF HAIRPIN R(GCGUUAAGUCGCA) | 6 | 5 | ETERNA_R00, OK2TRN_2A3, OK2TRN_DMS, SRSBCV_2A3, SRSBCV_DMS |
| 1HS4 | SOLUTION STRUCTURE OF RNA HAIRPIN LOOP UUAAAU AS PART OF HAIRPIN R(GCGUUAAAUCGCA) | 1 | 1 | OK7BLIB_2A3 |
| 1I46 | The solution structure of the mutant stem loop C 5'GUA3' triloop of brome mosaic virus (+) strand RNA | 4 | 4 | OK2TST_2A3, OK2TST_DMS, OK3TST_2A3, OK3TST_DMS |
| 1J4Y | Solution Structure of the Unmodified Anticodon Stem-loop from E. coli tRNA(Phe) | 6 | 5 | ARCHII_2A3, ARCHII_DMS, ETERNA_R00, PDB130_2A3, PDB130_DMS |
| 1JTW | Structure of SL4 RNA from the HIV-1 Packaging Signal | 6 | 6 | RFM100_2A3, RFM100_DMS, RFMREP_2A3, RFMREP_DMS, VIRWIN_2A3, VIRWIN_DMS |
| 1JU7 | NMR Solution Structure of the RNA Hairpin Binding Site for the Histone Stem-loop Binding Protein | 2 | 2 | PDB130_2A3, PDB130_DMS |
| 1JWC | NMR SOLUTION STRUCTURE OF THE RNA HAIRPIN BINDING SITE FOR THE HISTONE STEM-LOOP BINDING PROTEIN | 2 | 2 | PDB130_2A3, PDB130_DMS |
| 1JZC | THE SOLUTION STRUCTURE OF THE MUTANT 5'AUG3' TRILOOP IN THE RNA PROMOTER REGION OF THE BROME MOSAIC VIRUS GENOMIC (+)-RNA | 3 | 2 | OK3TST_2A3, OK3TST_DMS |

| PDB | Title | Datasets | Experiment/ probe sets | Set names |
| --- | --- | --- | --- | --- |
| 1KAJ | CONFORMATION OF AN RNA PSEUDOKNOT FROM MOUSE MAMMARY TUMOR VIRUS | 14 | 7 | ETERNA_P50, M2PK50_2A3, M2PK50_DMS, P50LIB_2A3, P50LIB_DMS, POS240_2A3, POS240_DMS |
| 1KKA | Solution Structure of the Unmodified Anticodon Stem-loop from E. coli tRNA(Phe) | 6 | 5 | ARCHII_2A3, ARCHII_DMS, ETERNA_R00, PDB130_2A3, PDB130_DMS |
| 1KPD | A MUTANT RNA PSEUDOKNOT THAT PROMOTES RIBOSOMAL FRAMESHIFTING IN MOUSE MAMMARY TUMOR VIRUS | 16 | 9 | ETERNA_P50, M2PK50_2A3, M2PK50_DMS, OK1LIB_2A3, OK1LIB_DMS, P50LIB_2A3, P50LIB_DMS, POS240_2A3, POS240_DMS |
| 1KXK | Crystal Structure of a RNA Molecule Containing Domain 5 and 6 of the Yeast ai5g Group II Self-splicing Intron | 2 | 2 | PDB130_2A3, PDB130_DMS |
| 1L1W | NMR structure of a SRP19 binding domain in human SRP RNA | 18 | 16 | ARCHII_2A3, ARCHII_DMS, PDB130_2A3, PDB130_DMS, PKBLNG_2A3, PKBLNG_DMS, POS240_2A3, POS240_DMS, RFM100_2A3, RFM100_DMS, RFMREP_2A3, RFMREP_DMS, RSTRND_2A3, RSTRND_DMS, SHPKNT_2A3, SHPKNT_DMS |
| 1LC6 | Solution Structure of the U6 Intramolecular Stem-loop RNA | 2 | 2 | PDB130_2A3, PDB130_DMS |
| 1ME1 | Chimeric hairpin with 2',5'-linked RNA loop and RNA stem | 87 | 60 | ARCHII_2A3, ARCHII_DMS, CMVBN3_1M7, ETERNA_P50, ETERNA_R00, ETERNA_R69, ETERNA_R70, ETERNA_R71, ETERNA_R72, ETERNA_R73, ETERNA_R74, ETERNA_R75, ETERNA_R76, ETERNA_R77, ETERNA_R80, ETERNA_R81, ETERNA_R82, ETERNA_R83, ETERNA_R84, ETERNA_R85, ETERNA_R86, ETERNA_R87, ETERNA_R88, ETERNA_R90, ETERNA_R91, ETERNA_R92, ETERNA_R93, ETERNA_R94, M2PK50_2A3, M2PK50_DMS, M2RFOK_DMS, M2RFPK_2A3, M2RFPK_DMS, OK2TRN_2A3, OK2TRN_DMS, OK2TST_2A3, OK2TST_DMS, OK3TST_2A3, OK3TST_DMS, OK6LIB_2A3, OK7BLIB_2A3, P50LIB_2A3, P50LIB_DMS, PDB130_2A3, PDB130_DMS, POS240_2A3, POS240_DMS, PSEUDOB_2A3, PSEUDOB_DMS, RFMREP_2A3, RFMREP_DMS, RNAMAK_2A3, RNAMAK_DMS, RYOS2_1M7, RYOS2_MG50, RYOS2_MGPH, TTRDEL_2A3, TTRDEL_DMS, TTRINS_2A3, TTRINS_DMS |
| 1MFJ | 3' Stem-Loop from Human U4 SNRNA | 2 | 2 | POS240_2A3, POS240_DMS |
| 1MFK | Structure of Prokaryotic SECIS mRNA Hairpin | 2 | 2 | PDB130_2A3, PDB130_DMS |
| 1N8X | Solution structure of HIV-1 Stem Loop SL1 | 1 | 1 | ETERNA_R84 |
| 1NA2 | Solution structure of the p2b hairpin from human telomerase RNA | 18 | 11 | ETERNA_P50, M2PK50_2A3, M2PK50_DMS, OK1LIB_2A3, OK1LIB_DMS, OK2TRN_2A3, OK2TRN_DMS, P50LIB_2A3, P50LIB_DMS, POS240_2A3, POS240_DMS |
| 1P5M | Solution Structure of HCV IRES Domain IIa | 2 | 1 | ETERNA_R00 |
| 1P5N | Solution Structure of HCV IRES Domain IIb | 2 | 1 | ETERNA_R00 |
| 1P5O | Solution Structure of HCV IRES Domain II | 10 | 5 | ETERNA_P90, M2PK90_2A3, M2PK90_DMS, P90LIB_2A3, P90LIB_DMS |
| 1P5P | Solution Structure of HCV IRES Domain II (minimized average structure) | 10 | 5 | ETERNA_P90, M2PK90_2A3, M2PK90_DMS, P90LIB_2A3, P90LIB_DMS |
| 1PJY | Solution structure of the HIV-1 frameshift inducing stem-loop RNA | 4 | 4 | OK3TST_2A3, OK3TST_DMS, PDB130_2A3, PDB130_DMS |
| 1Q75 | Solution structure of the dyskeratosis congenita mutant P2b hairpin from human telomerase RNA | 2 | 2 | SRSBCV_2A3, SRSBCV_DMS |
| 1Q9A | Crystal structure of the sarcin/ricin domain from E.coli 23S rRNA at 1.04 resolution | 7 | 7 | OK2TRN_2A3, OK2TRN_DMS, PDB130_2A3, PDB130_DMS, RYOS2_1M7, RYOS2_MG50, RYOS2_MGPH |
| 1R2P | Solution structure of domain 5 from the ai5(gamma) group II intron | 4 | 4 | OK3TST_2A3, OK3TST_DMS, PDB130_2A3, PDB130_DMS |
| 1RNG | SOLUTION STRUCTURE OF THE CUUG HAIRPIN: A NOVEL RNA TETRALOOP MOTIF | 8 | 7 | ETERNA_R00, OK2TRN_2A3, OK2TRN_DMS, OK2TST_2A3, OK2TST_DMS, OK3TST_2A3, OK3TST_DMS |

| PDB | Title | Datasets | Experiment/ probe sets | Set names |
|---|---|---|---|---|
| 1RNK | THE STRUCTURE OF AN RNA PSEUDOKNOT THAT CAUSES EFFICIENT FRAMESHIFTING IN MOUSE MAMMARY TUMOR VIRUS | 18 | 11 | ETERNA_P50, M2PK50_2A3, M2PK50_DMS, OK1LIB_2A3, OK1LIB_DMS, OK2TST_2A3, OK2TST_DMS, P50LIB_2A3, P50LIB_DMS, POS240_2A3, POS240_DMS |
| 1ROQ | Extending the Family of UNCG-like Tetraloop Motifs: NMR Structure of a CACG Tetraloop from Coxsackievirus B3 | 20 | 15 | 15KLIB_2A3, 15KLIB_DMS, 15KREP_2A3, 15KREP_DMS, ETERNA_R69, OK1LIB_2A3, OK1LIB_DMS, PDB130_2A3, PDB130_DMS, RFM100_2A3, RFM100_DMS, RFMREP_2A3, RFMREP_DMS, VIRWIN_2A3, VIRWIN_DMS |
| 1SLO | FIRST STEM LOOP OF THE SL1 RNA FROM CAENORHABDITIS ELEGANS | 8 | 8 | POS240_2A3, POS240_DMS, RFM100_2A3, RFM100_DMS, RFM130_2A3, RFM130_DMS, RFMREP_2A3, RFMREP_DMS |
| 1SLP | FIRST STEM LOOP OF THE SL1 RNA FROM CAENORHABDITIS ELEGANS | 8 | 8 | POS240_2A3, POS240_DMS, RFM100_2A3, RFM100_DMS, RFM130_2A3, RFM130_DMS, RFMREP_2A3, RFMREP_DMS |
| 1SY4 | Refined solution structure of the S. cerevisiae U6 INTRAMOLECULAR STEM LOOP (ISL) RNA USING RESIDUAL DIPOLAR COUPLINGS (RDCS) | 2 | 2 | PDB130_2A3, PDB130_DMS |
| 1SYZ | Solution structure of the S. Cerevisiae U6 intramolecular stem loop (ISL) RNA at pH 5.7 | 2 | 2 | PDB130_2A3, PDB130_DMS |
| 1VOP | CONSERVED RNA COMPONENT OF THE PEPTIDYL TRANSFERASE CENTER | 21 | 16 | ETERNA_R00, OK1LIB_2A3, OK1LIB_DMS, OK2TRN_2A3, OK2TRN_DMS, OK2TST_2A3, OK2TST_DMS, OK3TST_2A3, OK3TST_DMS, PDB130_2A3, PDB130_DMS, PTCWT_1M7, RFM100_2A3, RFM100_DMS, RFMREP_2A3, RFMREP_DMS |
| 1YMO | Solution structure of the P2b-P3 pseudoknot from human telomerase RNA | 16 | 9 | ETERNA_P50, M2PK50_2A3, M2PK50_DMS, OK1LIB_2A3, OK1LIB_DMS, P50LIB_2A3, P50LIB_DMS, POS240_2A3, POS240_DMS |
| 1Z43 | Crystal structure of 7S.S SRP RNA of M. jannaschii | 6 | 6 | ARCHII_2A3, ARCHII_DMS, PDB130_2A3, PDB130_DMS, POS240_2A3, POS240_DMS |
| 1ZIF | GAAA RNA TETRALOOP | 24 | 20 | M2PK90_2A3, M2RFPK_2A3, M2RFPK_DMS, OK1LIB_2A3, OK1LIB_DMS, OK2TRN_2A3, OK2TRN_DMS, OK2TST_2A3, OK2TST_DMS, OK3TST_2A3, OK3TST_DMS, OK6LIB_2A3, OK7ALIB_2A3, OK7BLIB_2A3, PDB130_2A3, PDB130_DMS, RFM100_2A3, RFM100_DMS, RFMREP_2A3, RFMREP_DMS |
| 1ZIG | GAGA RNA TETRALOOP | 6 | 6 | OK1LIB_2A3, OK1LIB_DMS, OK2TRN_2A3, OK2TRN_DMS, OK3TST_2A3, OK3TST_DMS |
| 1ZIH | GCAA RNA TETRALOOP | 19 | 17 | ETERNA_R74, M2RFPK_2A3, M2RFPK_DMS, OK1LIB_2A3, OK1LIB_DMS, OK2TRN_2A3, OK2TRN_DMS, PDB130_2A3, PDB130_DMS, PKBLNG_2A3, PKBLNG_DMS, RFM100_2A3, RFM100_DMS, RFMREP_2A3, RFMREP_DMS, SHPKNT_2A3, SHPKNT_DMS |
| 255D | CRYSTAL STRUCTURE OF AN RNA DOUBLE HELIX INCORPORATING A TRACK OF NON-WATSON-CRICK BASE PAIRS | 87 | 60 | ARCHII_2A3, ARCHII_DMS, CMVBN3_1M7, ETERNA_P50, ETERNA_R00, ETERNA_R69, ETERNA_R70, ETERNA_R71, ETERNA_R72, ETERNA_R73, ETERNA_R74, ETERNA_R75, ETERNA_R76, ETERNA_R77, ETERNA_R80, ETERNA_R81, ETERNA_R82, ETERNA_R83, ETERNA_R84, ETERNA_R85, ETERNA_R86, ETERNA_R87, ETERNA_R88, ETERNA_R90, ETERNA_R91, ETERNA_R92, ETERNA_R93, ETERNA_R94, M2PK50_2A3, M2PK50_DMS, M2RFOK_DMS, M2RFPK_2A3, M2RFPK_DMS, OK2TRN_2A3, OK2TRN_DMS, OK2TST_2A3, OK2TST_DMS, OK3TST_2A3, OK3TST_DMS, OK6LIB_2A3, OK7BLIB_2A3, P50LIB_2A3, P50LIB_DMS, PDB130_2A3, PDB130_DMS, POS240_2A3, POS240_DMS, PSEUDOB_2A3, PSEUDOB_DMS, RFMREP_2A3, RFMREP_DMS, RNAMAK_2A3, RNAMAK_DMS, RYOS2_1M7, RYOS2_MG50, RYOS2_MGPH, TTRDEL_2A3, TTRDEL_DMS, TTRINS_2A3, TTRINS_DMS |

| PDB | Title | Datasets | Experiment/ probe sets | Set names |
| --- | --- | --- | --- | --- |
| 283D | A CURVED RNA HELIX INCORPORATING AN INTERNAL LOOP WITH G-A AND A-A NON-WATSON-CRICK BASE PAIRING | 37 | 28 | ETERNA_R71, ETERNA_R74, ETERNA_R76, ETERNA_R77, ETERNA_R81, M2PK90_2A3, M2PK90_DMS, M2RFPK_2A3, M2RFPK_DMS, OK1LIB_2A3, OK1LIB_DMS, OK2TST_2A3, OK2TST_DMS, OK3TST_2A3, OK3TST_DMS, OK6LIB_2A3, OK7ALIB_2A3, OK7BLIB_2A3, PDB130_2A3, PDB130_DMS, RFM100_DMS, RFMREP_2A3, RFMREP_DMS, RYOS1_50C, RYOS1_MG50, RYOS1_MGPH, RYOS1_PH10, SHAPE_RYOS |
| 2A43 | Crystal Structure of a Luteoviral RNA Pseudoknot and Model for a Minimal Ribosomal Frameshifting Motif | 16 | 8 | ETERNA_P50, ETERNA_R00, P50LIB_2A3, P50LIB_DMS, PDB130_2A3, PDB130_DMS, POS240_2A3, POS240_DMS |
| 2EVY | GNYA tetranucleotide loops found in poliovirus oriL by in vivo SELEX (un)expectedly form a YNMG-like structure | 2 | 1 | ETERNA_R00 |
| 2F87 | Solution structure of a GAAG tetraloop in SRP RNA from Pyrococcus furiosus | 12 | 10 | ARCHII_2A3, ARCHII_DMS, OK1LIB_2A3, OK1LIB_DMS, OK2TRN_2A3, OK2TRN_DMS, OK2TST_2A3, OK2TST_DMS, OK3TST_2A3, OK3TST_DMS |
| 2F88 | Solution NMR structure of domain 5 from the Pyaiella littoralis (PL) group II intron | 2 | 2 | PDB130_2A3, PDB130_DMS |
| 2JR4 | NMR Solution Structure of the Anticodon of E.coli TRNA-VAL3 With no Modifications | 6 | 6 | ARCHII_2A3, ARCHII_DMS, OK2TRN_2A3, OK2TRN_DMS, PDB130_2A3, PDB130_DMS |
| 2JSE | NMR reveals absence of hydrogen bonding in adjacent UU and AG mismatches in an isolated internal loop from ribosomal RNA | 2 | 1 | ETERNA_R00 |
| 2K4C | tRNAPhe-based homology model for tRNAVal refined against base N-H RDCs in two media and SAXS data | 4 | 4 | ARCHII_2A3, ARCHII_DMS, PDB130_2A3, PDB130_DMS |
| 2K95 | Solution structure of the wild-type P2B-P3 pseudoknot of human telomerase RNA | 18 | 11 | ETERNA_P50, M2PK50_2A3, M2PK50_DMS, OK1LIB_2A3, OK1LIB_DMS, OK2TRN_2A3, OK2TRN_DMS, P50LIB_2A3, P50LIB_DMS, POS240_2A3, POS240_DMS |
| 2K96 | Solution structure of the RDC-refined P2B-P3 pseudoknot from human telomerase RNA (delta U177) | 16 | 9 | ETERNA_P50, M2PK50_2A3, M2PK50_DMS, OK1LIB_2A3, OK1LIB_DMS, P50LIB_2A3, P50LIB_DMS, POS240_2A3, POS240_DMS |
| 2KD8 | Solution structure of the stem-loop IIId of GBV-B IRES | 2 | 2 | VIRWIN_2A3, VIRWIN_DMS |
| 2KE6 | Solution Structure of K10 TLS RNA | 4 | 4 | RFM100_2A3, RFM100_DMS, RFMREP_2A3, RFMREP_DMS |
| 2KEZ | NMR structure of U6 ISL at pH 8.0 | 2 | 2 | PDB130_2A3, PDB130_DMS |
| 2KF0 | NMR structure of U6 ISL at pH 7.0 | 2 | 2 | PDB130_2A3, PDB130_DMS |
| 2KOC | NMR solution structure of a 14-mer hairpin RNA with cUUCGg tetraloop | 48 | 38 | ARCHII_2A3, ARCHII_DMS, ATPCON_DMS, ETERNA_R00, ETERNA_R69, ETERNA_R70, ETERNA_R71, ETERNA_R72, ETERNA_R73, ETERNA_R74, ETERNA_R75, ETERNA_R76, ETERNA_R77, ETERNA_R80, ETERNA_R81, ETERNA_R82, ETERNA_R83, ETERNA_R84, ETERNA_R85, ETERNA_R86, ETERNA_R91, ETERNA_R94, M2PK50_2A3, M2PK50_DMS, M2RFPK_2A3, M2RFPK_DMS, PDB130_2A3, PDB130_DMS, PKBHTP_2A3, POS240_2A3, POS240_DMS, RFMREP_2A3, RFMREP_DMS, RNAMAK_2A3, RNAMAK_DMS, RYOS2_1M7, RYOS2_MG50, RYOS2_MGPH |
| 2KPC | Structure determination of the top-loop of the conserved 3 terminal secondary structure in the genome of YFV | 2 | 2 | OK2TST_2A3, OK2TST_DMS |
| 2KRP | Solution structure of the E. coli tRNA-Arg2(acg) anticodon stem and loop | 2 | 2 | ARCHII_2A3, ARCHII_DMS |
| 2KVN | Phi29 E-loop hairpin | 4 | 3 | ETERNA_R00, OK3TST_2A3, OK3TST_DMS |

| PDB | Title | Datasets | Experiment/ probe sets | Set names |
| --- | --- | --- | --- | --- |
| 2LC8 | Solution structure of the MLV readthrough pseudoknot | 23 | 18 | ETERNA_P90, M2PK90_2A3, M2PK90_DMS, M2RFPK_2A3, M2RFPK_DMS, OK1LIB_2A3, OK1LIB_DMS, OK2TRN_2A3, P90LIB_2A3, P90LIB_DMS, POS240_2A3, POS240_DMS, PSEUDOB_2A3, PSEUDOB_DMS, RFM100_2A3, RFM100_DMS, RFMREP_2A3, RFMREP_DMS |
| 2LPS | Molecular dynamics re-refinement of domain 5 of the yeast ai5(gamma) group II intron | 4 | 4 | OK3TST_2A3, OK3TST_DMS, PDB130_2A3, PDB130_DMS |
| 2LPT | Molecular dynamics re-refinement of domain 5 of the Pylaiella littoralis group II intron | 2 | 2 | PDB130_2A3, PDB130_DMS |
| 2M8K | A pyrimidine motif triple helix in the Kluyveromyces lactis telomerase RNA pseudoknot is essential for function in vivo | 15 | 8 | ETERNA_P50, M2PK50_2A3, M2PK50_DMS, OK6LIB_2A3, P50LIB_2A3, P50LIB_DMS, POS240_2A3, POS240_DMS |
| 2MEQ | Structure of Helix 69 from Escherichia coli 23S Ribosomal RNA | 21 | 19 | ARCHII_2A3, ARCHII_DMS, OK1LIB_2A3, OK1LIB_DMS, OK2TRN_2A3, OK2TRN_DMS, OK2TST_2A3, OK2TST_DMS, OK3TST_2A3, OK3TST_DMS, PDB130_2A3, PDB130_DMS, RFM100_2A3, RFM100_DMS, RFMREP_2A3, RFMREP_DMS, RYOS2_1M7, RYOS2_MG50, RYOS2_MGPH |
| 2N4L | Solution Structure of the HIV-1 Intron Splicing Silencer and its Interactions with the UP1 Domain of hnRNP A1 | 1 | 1 | reactivity_reactivity |
| 2N8V | An NMR/SAXS structure of the PKI domain of the honeybee dicistrovirus, Israeli acute paralysis virus (IAPV) IRES | 4 | 4 | PDB130_2A3, PDB130_DMS, POS240_2A3, POS240_DMS |
| 2NBX | Solution structure of the J-K region of EMCV IRES | 3 | 3 | PDB130_2A3, PDB130_DMS, reactivity-shape_reactivity-shape |
| 2TPK | AN INVESTIGATION OF THE STRUCTURE OF THE PSEUDOKNOT WITHIN THE GENE 32 MESSENGER RNA OF BACTERIOPHAGE T2 USING HETERONUCLEAR NMR METHODS | 16 | 9 | ETERNA_P50, M2PK50_2A3, M2PK50_DMS, OK1LIB_2A3, OK1LIB_DMS, P50LIB_2A3, P50LIB_DMS, POS240_2A3, POS240_DMS |
| 2Y95 | Solution structure of AUCG tetraloop hairpin found in human Xist RNA A-repeats essential for X-inactivation | 2 | 2 | OK2TRN_2A3, OK2TRN_DMS |
| 2ZY6 | Crystal structure of a truncated tRNA, TPHE39A | 2 | 2 | PDB130_2A3, PDB130_DMS |
| 387D | RNA Pseudoknot with 3D Domain Swapping | 12 | 5 | ETERNA_P50, P50LIB_2A3, P50LIB_DMS, PDB130_2A3, PDB130_DMS |
| 3D0X | Crystal Structure of the unbound lysine riboswitch | 2 | 2 | POS240_2A3, POS240_DMS |
| 3IQP | SAM-I riboswitch from T. tencongensis variant A94G apo form | 5 | 4 | 15KLIB_2A3, 15KLIB_DMS, 15KREP_2A3, 15KREP_DMS |
| 3L0U | The crystal structure of unmodified tRNAPhe from Escherichia coli | 2 | 2 | PDB130_2A3, PDB130_DMS |
| 3R4F | Prohead RNA | 2 | 2 | PDB130_2A3, PDB130_DMS |
| 3VRS | Crystal structure of fluoride riboswitch, soaked in Mn2+ | 15 | 11 | OK7ALIB_2A3, P90LIB_2A3, P90LIB_DMS, PDB130_2A3, PDB130_DMS, POS240_2A3, POS240_DMS, RFM100_2A3, RFM100_DMS, RFMREP_2A3, RFMREP_DMS |
| 413D | A'-FORM RNA DOUBLE HELIX IN THE SINGLE CRYSTAL STRUCTURE OF R(UGAGCUUCGGCUC) | 55 | 42 | ARCHII_2A3, ARCHII_DMS, ETERNA_R00, ETERNA_R69, ETERNA_R70, ETERNA_R71, ETERNA_R72, ETERNA_R73, ETERNA_R74, ETERNA_R75, ETERNA_R76, ETERNA_R77, ETERNA_R80, ETERNA_R81, ETERNA_R82, ETERNA_R83, ETERNA_R84, ETERNA_R85, ETERNA_R86, ETERNA_R87, ETERNA_R88, ETERNA_R90, ETERNA_R91, ETERNA_R92, ETERNA_R94, ETERNA_R95, OK3TST_2A3, OK3TST_DMS, OK7BLIB_2A3, PDB130_2A3, PDB130_DMS, POS240_2A3, POS240_DMS, PSEUDOB_2A3, PSEUDOB_DMS, RFMREP_2A3, RFMREP_DMS, RNAMAK_2A3, RNAMAK_DMS, RYOS2_1M7, RYOS2_MG50, RYOS2_MGPH |

| PDB | Title | Datasets | Experiment/ probe sets | Set names |
| --- | --- | --- | --- | --- |
| 480D | CRYSTAL STRUCTURE OF THE SARCIN/RICIN DOMAIN FROM E. COLI 23 S RRNA | 7 | 7 | OK2TRN_2A3, OK2TRN_DMS, PDB130_2A3, PDB130_DMS, RYOS2_1M7, RYOS2_MG50, RYOS2_MGPH |
| 483D | CRYSTAL STRUCTURE OF THE SARCIN/RICIN DOMAIN FROM E. COLI 23 S RRNA | 7 | 7 | OK2TRN_2A3, OK2TRN_DMS, PDB130_2A3, PDB130_DMS, RYOS2_1M7, RYOS2_MG50, RYOS2_MGPH |
| 4C4Q | Cryo-EM map of the CSFV IRES in complex with the small ribosomal 40S subunit and DHX29 | 2 | 2 | POS240_2A3, POS240_DMS |
| 4ENC | Crystal structure of fluoride riboswitch | 15 | 11 | OK7ALIB_2A3, P90LIB_2A3, P90LIB_DMS, PDB130_2A3, PDB130_DMS, POS240_2A3, POS240_DMS, RFM100_2A3, RFM100_DMS, RFMREP_2A3, RFMREP_DMS |
| 4FNJ | Utilizing the GAAA tetraloop/receptor to facilitate crystal packing and structure determination of a CUG RNA helix | 2 | 2 | PDB130_2A3, PDB130_DMS |
| 4K27 | Myotonic Dystrophy Type 2 RNA: Structural Studies and Designed Small Molecules that Modulate RNA Function | 2 | 2 | PDB130_2A3, PDB130_DMS |
| 4P8Z | Speciation of a group I intron into a lariat capping ribozyme | 3 | 3 | OK7BLIB_2A3, POS240_2A3, POS240_DMS |
| 4PQV | Crystal structure of an Xrn1-resistant RNA from the 3' untranslated region of a flavivirus (Murray Valley Encephalitis virus) | 4 | 4 | PDB130_2A3, PDB130_DMS, POS240_2A3, POS240_DMS |
| 4RBQ | 32 base pair oligo(U) RNA | 2 | 2 | PDB130_2A3, PDB130_DMS |
| 5DA6 | Atomic resolution crystal structure of double-stranded RNA 32 base pairs long determined from random starting phases angles in the presence of pseudo translational symmetry using the direct methods program SIR2014 | 2 | 2 | PDB130_2A3, PDB130_DMS |
| 5IEM | NMR structure of the 5'-terminal hairpin of the 7SK snRNA | 3 | 3 | PDB130_2A3, PDB130_DMS, RNAPZ11_STD |
| 5KH8 | Solution structures of the apo state fluoride riboswitch | 2 | 2 | POS240_2A3, POS240_DMS |
| 5KMZ | Solution NMR structure of Tetrahymena telomerase RNA pseudoknot | 20 | 13 | ETERNA_P50, M2PK50_2A3, M2PK50_DMS, P50LIB_2A3, P50LIB_DMS, PDB130_2A3, PDB130_DMS, PKBHTP_2A3, PKBHTP_DMS, POS240_2A3, POS240_DMS, PSEUDOB_2A3, PSEUDOB_DMS |
| 5LSN | SINEB2 element of the long non-coding RNA activator of translation AS Uchl1 | 2 | 2 | OK3TST_2A3, OK3TST_DMS |
| 6AAS | Solution Structure for helix 45 in 3' end of 12S rRNA | 2 | 2 | PDB130_2A3, PDB130_DMS |
| 6BY4 | Single-State 14-mer UUCG Tetraloop calculated from Exact NOEs | 48 | 38 | ARCHII_2A3, ARCHII_DMS, ATPCON_DMS, ETERNA_R00, ETERNA_R69, ETERNA_R70, ETERNA_R71, ETERNA_R72, ETERNA_R73, ETERNA_R74, ETERNA_R75, ETERNA_R76, ETERNA_R77, ETERNA_R80, ETERNA_R81, ETERNA_R82, ETERNA_R83, ETERNA_R84, ETERNA_R85, ETERNA_R86, ETERNA_R91, ETERNA_R94, M2PK50_2A3, M2PK50_DMS, M2RFPK_2A3, M2RFPK_DMS, PDB130_2A3, PDB130_DMS, PKBHTP_2A3, POS240_2A3, POS240_DMS, RFMREP_2A3, RFMREP_DMS, RNAMAK_2A3, RNAMAK_DMS, RYOS2_1M7, RYOS2_MG50, RYOS2_MGPH |

| PDB | Title | Datasets | Experiment/ probe sets | Set names |
|---|---|---|---|---|
| 6BY5 | Two-State 14-mer UUCG Tetraloop calculated from Exact NOEs (State one: Conformers 1-5, State Two: Conformers 6-10) | 48 | 38 | ARCHII_2A3, ARCHII_DMS, ATPCON_DMS, ETERNA_R00, ETERNA_R69, ETERNA_R70, ETERNA_R71, ETERNA_R72, ETERNA_R73, ETERNA_R74, ETERNA_R75, ETERNA_R76, ETERNA_R77, ETERNA_R80, ETERNA_R81, ETERNA_R82, ETERNA_R83, ETERNA_R84, ETERNA_R85, ETERNA_R86, ETERNA_R91, ETERNA_R94, M2PK50_2A3, M2PK50_DMS, M2RFPK_2A3, M2RFPK_DMS, PDB130_2A3, PDB130_DMS, PKBHTP_2A3, POS240_2A3, POS240_DMS, RFMREP_2A3, RFMREP_DMS, RNAMAK_2A3, RNAMAK_DMS, RYOS2_1M7, RYOS2_MG50, RYOS2_MGPH |
| 6DVK | Computationally designed mini tetraloop-tetraloop receptor by the RNAMake program - construct 6 (miniTTR 6) | 10 | 8 | 15KLIB_2A3, 15KLIB_DMS, 15KREP_2A3, 15KREP_DMS, PDB130_2A3, PDB130_DMS, POS240_2A3, POS240_DMS |
| 6E7L | Structure of a dimerized UUCG motif | 2 | 2 | PDB130_2A3, PDB130_DMS |
| 6JXM | Crystal Structure of phi29 pRNA domain II | 2 | 2 | PDB130_2A3, PDB130_DMS |
| 6UES | Apo SAM-IV Riboswitch | 4 | 4 | PDB130_2A3, PDB130_DMS, POS240_2A3, POS240_DMS |
| 6VAR | 61 nt human Hepatitis B virus epsilon pre-genomic RNA | 6 | 4 | RFM100_2A3, RFM100_DMS, RFMREP_2A3, RFMREP_DMS |
| 6VUH | APO PreQ1 riboswitch aptamer grown in Mn2+ | 2 | 2 | POS240_2A3, POS240_DMS |
| 6WLJ | ATP-TTR-3 with AMP models, 9.6 Angstrom resolution | 3 | 3 | FSEATTR_SYN, PDB130_2A3, PDB130_DMS |
| 6WLK | Apo ATP-TTR-3 models, 10.0 Angstrom resolution | 3 | 3 | FSEATTR_SYN, PDB130_2A3, PDB130_DMS |
| 6WLQ | Apo SAM-IV riboswitch models, 4.7 Angstrom resolution | 4 | 4 | PDB130_2A3, PDB130_DMS, POS240_2A3, POS240_DMS |
| 6WLR | SAM-IV riboswitch with SAM models, 4.8 Angstrom resolution | 4 | 4 | PDB130_2A3, PDB130_DMS, POS240_2A3, POS240_DMS |
| 6WLT | Apo V. cholerae glycine riboswitch models, 4.8 Angstrom resolution | 2 | 2 | POS240_2A3, POS240_DMS |
| 6WLU | V. cholerae glycine riboswitch with glycine models, 5.7 Angstrom resolution | 2 | 2 | POS240_2A3, POS240_DMS |
| 6XRZ | The 28-kDa Frameshift Stimulation Element from the SARS-CoV-2 RNA Genome | 29 | 22 | 15KLIB_2A3, 15KLIB_DMS, 15KREP_2A3, 15KREP_DMS, COVID_FSE, ETERNA_P90, M2PK90_2A3, M2PK90_DMS, OK1LIB_2A3, OK1LIB_DMS, OK6LIB_2A3, P90LIB_2A3, P90LIB_DMS, PDB130_2A3, PDB130_DMS, PLUSFSE_COV, POS240_2A3, POS240_DMS, SRSBCV_2A3, SRSBCV_DMS, VIRWIN_2A3, VIRWIN_DMS |
| 6XWJ | Constitutive decay element CDE2 from human 3'UTR | 7 | 7 | 1M7_1M7, 5NIA_5NIA, DMS_DMS, NAI_NAI, NMIA_NMIA, PDB130_2A3, PDB130_DMS |
| 6XXA | Constitutive decay element CDE2 from human 3'UTR | 2 | 2 | PDB130_2A3, PDB130_DMS |
| 7JU1 | The FARFAR-NMR Ensemble of 29-mer HIV-1 Trans-activation Response Element RNA (N=20) | 3 | 2 | ETERNA_R00, ETERNA_R84 |
| 7K16 | Tamana Bat Virus xrRNA1 | 10 | 5 | ETERNA_P90, M2PK90_2A3, M2PK90_DMS, P90LIB_2A3, P90LIB_DMS |
| 7KUC | Ax1 Domain of VEGF Readthrough Element | 2 | 2 | OK2TST_2A3, OK2TST_DMS |
| 7KUD | Ax2 Domain of VEGF Readthrough Element | 4 | 4 | RFM100_2A3, RFM100_DMS, RFMREP_2A3, RFMREP_DMS |
| 7LYG | Zika virus RNA promoter stem-loop A with tRNA-scaffold | 2 | 2 | POS240_2A3, POS240_DMS |
| 7VFT | Crystal structure of rGGGC(CAG)5GUCC oligo | 2 | 2 | PDB130_2A3, PDB130_DMS |
| 7Y2B | Crystal structure of CUG repeat RNA duplex containing U-U mismatches | 16 | 12 | OK1LIB_2A3, OK1LIB_DMS, OK2TRN_2A3, OK2TRN_DMS, OK2TST_2A3, OK2TST_DMS, OK3TST_2A3, OK3TST_DMS, RFM100_2A3, RFM100_DMS, RFMREP_2A3, RFMREP_DMS |

| PDB | Title | Datasets | Experiment/ probe sets | Set names |
| --- | --- | --- | --- | --- |
| 8CLR | Integrated NMR/MD structure determination of a dynamic and thermodynamically stable CUUG RNA tetraloop | 2 | 2 | OK3TST_2A3, OK3TST_DMS |
| 8FCS | Structure of pre-miR-31 reveals an active role in Dicer processing | 4 | 4 | RFM100_2A3, RFM100_DMS, RFMREP_2A3, RFMREP_DMS |
| 8QO5 | Conserved Structures and Dynamics in 5-Proximal Regions of Betacoronavirus RNA Genomes | 2 | 2 | COVID_UTR, FWSL26_UTR |
| 8SCF | TCEIII NMR Structure | 4 | 4 | RFM100_2A3, RFM100_DMS, RFMREP_2A3, RFMREP_DMS |
| 8THV | FARFAR-NMR ensemble of HIV-1 TAR with apical loop capturing ground and excited conformational states | 3 | 2 | ETERNA_R00, ETERNA_R84 |
| 8TNS | Solution structure of poly(UG) RNA (GU)12 G-quadruplex | 19 | 11 | OK1LIB_2A3, OK1LIB_DMS, OK2TRN_2A3, OK2TRN_DMS, OK2TST_2A3, OK2TST_DMS, OK3TST_2A3, OK3TST_DMS, OK7ALIB_2A3, POS240_2A3, POS240_DMS |
| 8UPY | Methanosarcine mazei tRNAPyl in A-site of ribosome | 2 | 2 | PDB130_2A3, PDB130_DMS |
| 8UYE | BtCoV-HKU5 5' proximal stem-loop 5, conformation 1 | 2 | 2 | M2SL5_2A3, M2SL5_DMS |
| 8UYG | BtCoV-HKU5 5' proximal stem-loop 5, conformation 2 | 2 | 2 | M2SL5_2A3, M2SL5_DMS |
| 8UYJ | BtCoV-HKU5 5' proximal stem-loop 5, conformation 4 | 2 | 2 | M2SL5_2A3, M2SL5_DMS |
| 8UYK | MERS 5' proximal stem-loop 5, conformation 1 | 2 | 2 | M2SL5_2A3, M2SL5_DMS |
| 8UYL | MERS 5' proximal stem-loop 5, conformation 2 | 2 | 2 | M2SL5_2A3, M2SL5_DMS |
| 8UYM | MERS 5' proximal stem-loop 5, conformation 3 | 2 | 2 | M2SL5_2A3, M2SL5_DMS |
| 8UYS | SARS-CoV-2 5' proximal stem-loop 5 | 4 | 4 | COVID_UTR, FWSL26_UTR, M2SL5_2A3, M2SL5_DMS |
| 9CXF | Cryo-EM structure of the Rail RNA motif | 3 | 3 | OK7BLIB_2A3, POS240_2A3, POS240_DMS |
| 9ECQ | NMR solution structure of tRNA-Arg-UCU-4-1 anticodon stem loop with no chemical modifications | 5 | 2 | ETERNA_R86, ETERNA_R87 |
| 9ELY | raiA RNA motif (Clostridium acetobutylicum) | 3 | 3 | OK7BLIB_2A3, POS240_2A3, POS240_DMS |
| 9SXV | NMR structure determination of a dynamic and thermodynamically stable CUUG RNA tetraloop | 2 | 2 | OK3TST_2A3, OK3TST_DMS |
| 9SY4 | NMR structure determination of a dynamic and thermodynamically stable CUUG RNA tetraloop without restrained loop base pair | 2 | 2 | OK3TST_2A3, OK3TST_DMS |
| 9YN7 | De Novo RNA Pseudocycle, pC2-240-0 | 1 | 1 | OK7BLIB_2A3 |